\documentclass{article}
\usepackage[final]{unireps_2026}
\usepackage[utf8]{inputenc} % allow utf-8 input
\usepackage[T1]{fontenc}    % use 8-bit T1 fonts
\usepackage{hyperref}       % hyperlinks
\usepackage{url}            % simple URL typesetting
\usepackage{booktabs}       % professional-quality tables
\usepackage{amsfonts}       % blackboard math symbols
\usepackage{nicefrac}       % compact symbols for 1/2, etc.
\usepackage{microtype}      % microtypography
\usepackage{xcolor}

\usepackage{booktabs} 
\usepackage{tabularx} 
\usepackage{amsmath}
\usepackage{array}% colors

\usepackage{xcolor}        

\usepackage[normalem]{ulem}
\newif\ifrevmarks \revmarkstrue
\ifrevmarks
  \newcommand{\rev}[1]{{\color{blue}#1}}
  \newcommand{\del}[1]{{\color{red}\sout{#1}}}
\else
  \newcommand{\rev}[1]{#1}
  \newcommand{\del}[1]{}
\fi
\title{Are we aligned yet?}

\author{%
  Shiyun Dong \\
  Université Paris Cité\\
  Paris, France \\
  \texttt{shiyun.dong@etu.u-paris.fr} \\
  \And
  Minh Vu Pham \\
  IT:U Austria \\
  Linz, Austria \\
  \texttt{minhvu.pham@it-u.at} \\
  \AND
  Jie Mei \\
  IT:U Austria \\
  Linz, Austria \\
  \texttt{jie.mei@it-u.at} \\
}

\begin{document}

\maketitle

\begin{abstract}
  Large language models (LLMs) are the first artifacts capable of producing open-ended, human-like language. A growing body of research suggests that their activation patterns can predict human neural responses. These findings are increasingly viewed as evidence that LLMs and brains compute similarly. This inference is called LLMorphism by some, a heuristic in which fluent language is treated as evidence of a mind. Here, we categorize the claims made by brain-LLM alignment studies into four levels of increasing strength, ranging from linear predictivity to LLMs as theories of cognition, and show that the stronger claims rest on weak methodological grounds. Reported alignment can be inflated by various confounds and is highly dependent on the choice of similarity measure. In addition, claims of a shared mechanism tend to fail under targeted, controlled testing. Finally, we present design principles that alignment studies must meet before drawing conclusions about human cognition based on observations from LLMs.
\end{abstract}

\section{Introduction}
\paragraph{Natural language, the imitation game, and the ELIZA effect.}
When Turing proposed the imitation game, he made a deliberately modest move: he replaced the question ``can machines think?'', which he considered ``too meaningless to deserve discussion'', with a question of linguistic impersonation \citep{turing1950}. Turing never claimed that conversational competence \emph{constitutes} thought. Only that, in the absence of access to internal mechanisms, linguistic behavior is the most prevailing evidence we have. This evidential privilege runs across disciplines. %Descartes singled out language as the decisive mark separating minds from mechanisms \citep{descartes1637, chomsky1966}; 
Linguistics posits that human language is the only natural communication system exhibiting systematicity and compositionality \citep{hockett1960, chomsky1965, fodor1975}; and neuroscience adds that it underlies a dedicated, functionally selective cortical network present in every neurotypical human \citep{fedorenko2011}. For observers, fluent, articulated speech is among the most potent triggers of the intentional stance and of mind attribution \citep{dennett1987, epley2007}, so potent that even ELIZA's shallow pattern matching elicited attributions of understanding from users aware of its mechanical nature \citep{weizenbaum1966}. %When Turing needed a single observable behavior to stand in as a proxy for thought, language was thus arguably the first and only choice. 
Here, by language, we mean natural language: \textbf{a public, interpersonal code}, first and foremost a tool for communication \citep{tomasello2008, fedorenko2024}.

% By \emph{language}, we mean natural language: a conventionalized system pairing perceptible forms with meanings through compositional syntax and semantics \citep{chomsky1965} and context-sensitive pragmatics \citep{grice1975}. It is \textbf{a public, interpersonal code}, first and foremost a tool for communication \citep{tomasello2008, fedorenko2024}.
%, and must be strictly distinguished from Fodor's ``language of thought'', the hypothesized \textbf{internal representations} over which cognition operates \citep{fodor1975}.

\paragraph{The only game in town, and the neo-ELIZA effect, in 2026.}
Three quarters of a century after Turing's test, Large Language Models (LLMs) became the first artifact to produce open-ended, contextually appropriate language that helped them ace Turing's test. Nowadays, in controlled three-party tests, a persona-prompted LLM is now judged human more often than its actual human contestants \citep{Jones_2025}. What has followed, however, is not the modest conclusion Turing's test points to, but a rather overstretching one: because (A) LLMs accomplish all of their tasks essentially \emph{through natural language}, and (B) natural language has historically been considered the most distinguished representation of the human mind, their success invites the inference that (A) they instantiate the same form of intelligence as we do, and (B) our cognition can be understood through LLMs. Brain-LLM alignment research has seen a vigorous surge in recent years, with its central methodology focusing on aligning LLM activation patterns to human neural responses, and, increasingly, LLM outputs to human behavioral data.

% Nowhere has this been more systematic than in brain--LLM alignment research, which has seen a vigorous surge in recent years. Its central methodology fits LLM activations to human neural responses (fMRI, MEG, ECoG, EEG) to the same natural language stimuli \citep{schrimpf2021, goldstein2022}, complemented by representational similarity analysis \citep{kriege2008}, temporal alignment, and topological summaries. 

The empirical yield appears real and striking, as alignment studies put forward various claims, ranging from linear predictivity to LLMs as candidate theories of human cognition (Section~\ref{study_list}). This leap from ``LLM activations linearly predict brain responses'' to ``LLMs and brains compute alike'' is what \citet{capraro2026} names \emph{LLMorphism}, a neo-ELIZA effect in which the entrenched heuristic runs backwards: if LLMs can speak like humans, perhaps LLMs and humans think alike.

% alignment scales sublinearly with model size, peaks in middle layers, tracks formal linguistic competence during training, and is already substantial in untrained architectures \citep{alkhamissi2024, alkhamissi2025}. Landmark papers accordingly announced ``shared computational principles'' \citep{goldstein2022} and a convergence ``on predictive processing'' \citep{schrimpf2021}, casting LLMs as candidate models of human cognition \textit{in silico}. 

\section{Scope and motivation}

The premise motivating this study is that \textit{natural language is not the language of thought}. Formal logical reasoning does not recruit the language network and can survive its destruction in individuals with severe aphasia \citep{kean2026}. Further, formal linguistic competence dissociates from functional competence in LLMs themselves \citep{mahowald2024}. This aligns with \citet{marr1982}'s three complementary levels at which an information-processing system can be analyzed: \emph{\textbf{computational}} (what problem is solved and why), \emph{\textbf{algorithmic}} (the representations and procedures that solve the problem), and  \emph{\textbf{implementational}} (how these procedures are realized). 
% Hence, success \emph{through} natural language and statistically significant alignment, on their own, cannot guarantee human-like cognition.

Natural language is the input--output interface that LLMs and humans share, and this shared task of language use is, at most, a computational level, rendering the LLM-human agreement \textit{a priori} partial, since the computational level specifies the different goals of a computation: next-token prediction for LLMs, and communication between interlocutors for humans \citep{fedorenko2024}. The language of thought, by contrast, is a hypothesis about the algorithmic level, i.e., the representations over which cognition operates. In humans, the system that underpins computations relevant to linguistic function is not the one that carries out reasoning \citep{kean2026}. The three levels in \citet{marr1982} are, moreover, not strictly bound: a computational-level description admits many algorithms, and an algorithm admits many implementations. Success \emph{through} natural language therefore underdetermines the algorithms that lead to such success in LLMs, and alignment, even statistically significant, cannot guarantee human-like cognition on its own.

% Our central argument takes the form of a dilemma: the statistically significant alignment does not guarantee human cognition

% either LLMs instantiate a form of cognition different from the human one, or they are merely claimed to instantiate the same one. 

This premise puts the inference from LLMs to humans in a dilemma. On one hand, if LLMs instantiate a form of cognition different from ours, then alignment findings, however statistically robust, do not illuminate human cognition. A linear mapping from one system's states to another's measurements is compatible with profound mechanistic disanalogy, since linear predictivity is a property of the mapping between the two systems and can not itself be considered a discovery about the target system. On the other hand, if LLMs are claimed to instantiate human-like cognition, the equivalence claim fails at almost every level at which it can be examined: architecture, learning mechanism, model behaviors, and methodology. 
% \rev{In Marr's terms, the first horn concedes agreement at the computational level, which is cheap because it is multiply realizable; the second asserts agreement at the algorithmic level, which requires a kind of evidence that alignment studies rarely collect (Section~\ref{metrics}).} 
In this study, we focus on the methodological shortcomings. Meanwhile, we put forward three disclaimers: (A) This is not an argument against LLMs as frontier engineering artifacts. (B) We take no issue with the reverse direction, using human neural and behavioral data to improve and interpret LLMs. (C) We do not claim that human--LLM comparison is invalid \textit{per se}, as computational parallels (prediction, compression, statistical generalization) have been observed. 

% On one hand, alignment findings, however statistically robust, do not illuminate human cognition: a linear map from one system's states to another's measurements is compatible with profound mechanistic disanalogy, since predictivity is a property of the mapping, not a discovery about the target; 
% the computational resources devoted to such studies, for the purpose of understanding the mind, may very well be misallocated. 
% On the other hand, the equivalence claim fails at every level at which it can be examined: architecture, learning mechanism, model behaviors, and methodology. 

% In this study, we focus on the methodological shortcomings.
% In this study, we place this interpretive leap under scrutiny.
% In its calibrated form: as of mid-2026, the field has produced no interpretation-level finding about human cognition that survives rigorous testing. 

% Meanwhile, we put forward three disclaimers:
% \begin{enumerate}
%     \item This is not an argument against LLMs as frontier engineering artifacts.
%     \item We take no issue with the reverse direction, using human neural and behavioral data to improve and interpret LLMs.
%     \item We do not claim that human--LLM comparison is invalid \textit{per se}, as computational parallels (prediction, compression, statistical generalization) have been observed.
% \end{enumerate}

Specifically, our target is the epistemic direction that goes from LLMs to deriving conclusions about \emph{human} cognition, and the inflation of partial, often one-level similarity into shared computational principles between the two. The critique is accordingly not eliminativist, but rather an argument for redirection: toward neuro-inspired learning as an interpretability strategy, and toward neuro-symbolic architectures that address the language/cognition dissociation seriously at the design level.

\section{State of the art of the alignment studies}
\label{study_list}
Brain--LLM alignment research is partly inspired by vision neuroscience, where networks optimized for object recognition predicted responses in the primate ventral stream better than models built from scratch \citep{Yamins_2014}. \citet{Schrimpf_2020} then proposed to formalize the model–brain predictivity, \textit{Brain Score}, as a benchmark for unified models. Brain–LLM alignment research has then surged. The field now spans fMRI, MEG, ECoG and EEG, as well as behavioral data, using encoding models \citep{schrimpf2021, goldstein2022}, representational similarity analysis (RSA) \citep{kriege2008}, temporal alignment, and topological summaries.

% The field now spans various neurophysiological methods and different data modalities, and has emerged in the domain of behavioral studies. The central methodology departs from fitting LLM activations to human neural responses (fMRI, MEG, ECoG, EEG) under the same natural language stimuli \citep{schrimpf2021, goldstein2022}, to further representational similarity analysis \citep{kriege2008}, temporal alignment, and topological summaries. 

We present what the literature states and the conclusions it draws, with representative studies listed in Table~\ref{tab:alignment-studies}. The claims can be categorized into 4 levels, with each level being stronger than the previous:
\begin{itemize}
    \item Level 1: \textbf{\textit{linear predictivity}}. Internal activations of LLMs, mapped through a fitted linear transform, predict held-out neural responses to linguistic stimuli above chance. This is the field's foundational empirical fact, which this study does not dispute. It is not a claim about the brain or LLMs at any of Marr's levels. Rather, it is a property of the mapping.
    \item Level 2: \textbf{\textit{representational convergence}}. Its most conservative statement is that LLMs represent linguistic information similarly enough to humans so as to enable relatively accurate brain encoding and decoding during language processing, inferred indirectly from linear predictivity. This claim concerns the geometrical features of representations, not the processes that produce them. It targets the representational aspect of the algorithmic level.
    \item Level 3: \textbf{\textit{shared computational principles}}. The brain--LLM alignment is not a coincidence of shared representations, but rather because the two compute similarly. This level is an attempt to explain why Level 1 holds. Its core claims concern the computational level, i.e., a shared objective such as next-word prediction. More radically, it can extend to the algorithmic level, i.e., shared processing mechanisms.
    \item Level 4: \textbf{\textit{LLMs as theories of cognition}}. Under interpretations at this level, the inner workings of LLMs are treated as a candidate theory of cognition \textit{in silico}, going beyond being just an instrument for probing the brain. Claims at this level can be based on neural and/or behavioral evidence. They target both the computational and algorithmic levels: a theory of cognition must specify not only what is computed but how.
    % Such claims are most often advanced in programmatic and theoretical work, e.g., that LLMs implement genuine theories of language \citep{piantadosi2024}, or that they can show how far statistical learning goes in explaining language acquisition \citep{contreraskallens2023}. Centaur \citep{Binz_2025} is the most extensive attempt to support them empirically.}
\end{itemize}

\begin{table}[h]
  \caption{Representative alignment studies and the level of claim asserted (L1–L4, Section \ref{study_list}). $\neg$ represents studies that examine a claim made at this level.}
  % \rev{ Two theoretical works are listed under L4 to show that claims at this level are not specific to Centaur.}}
  \label{tab:alignment-studies}
  \centering
  \footnotesize
  \setlength{\tabcolsep}{4pt}
  \begin{tabularx}{\textwidth}{@{}l>{\raggedright\arraybackslash}X>{\raggedright\arraybackslash}Xlc@{}}
    \toprule
    Study & Model(s) & Data / paradigm & Claim \\
    \midrule
    \multicolumn{4}{@{}l}{\textit{Representational convergence}} \\
    \addlinespace[2pt]
    \citet{Kumar_2024}       & BERT (headwise transformations) & fMRI, naturalistic stories & L2 \\
    \citet{Hosseini_2024} & GPT-2, $\sim$100M-word training & fMRI, sentence \& passage reading & L2 \\
    \citet{Gao_2025}    & Base vs.\ instruction-tuned LLM & Eye-tracking + fMRI, naturalistic reading & L2 \\
    \citet{Kauf_2024}       & GPT2-XL & fMRI, perturbed sentences & L2 \\
    \citet{Tang_2023}      & GPT (fine-tuned) & fMRI, 3 participants, stories & L2 \\
    \citet{Tuckute_2024}    & GPT2-XL encoding model & fMRI, 1000 sentences, held-out participants & L2 \\
    \midrule
    \multicolumn{4}{@{}l}{\textit{Shared computational principles}} \\
    \addlinespace[2pt]
    \citet{schrimpf2021}    & 43 models incl.\ GPT-2 family & fMRI + ECoG, 3 datasets & L3 \\
    \citet{goldstein2022}   & GPT-2 & ECoG, 9 patients, 30-min podcast & L3 \\
    \citet{Caucheteux_2023} & GPT-2 & fMRI, 304 participants, stories & L3 \\
    \citet{Raugel_2025}     & 22 LLMs & MEG, audiobook & L3 \\
    \midrule
    \multicolumn{4}{@{}l}{\textit{LLMs as theories of cognition}} \\
    \addlinespace[2pt]
    \citet{Binz_2025}    & Centaur (Llama 3.1 70B), fine-tuned & Psych-101: 160 experiments, $>$60k participants; fMRI encoding (two-step task, sentence reading) & L4 \\
    \citet{piantadosi2024} & LLMs (general) & Theoretical argument; grammar and acquisition & \rev{L4} \\
    % \rev{\citet{contreraskallens2023}} & \rev{LLMs (general)} & \rev{Position paper; statistical learning in acquisition} & \rev{L4} \\
    \midrule
    \multicolumn{4}{@{}l}{\textit{Interpretation-level tests}} \\
    \addlinespace[2pt]
    \citet{Antonello_2023} & GPT-family LMs & fMRI, narrative listening & $\neg$L3 \\
    \citet{Hadidi_2026}   & Trained \& untrained LLMs & 3 neural datasets & $\neg$L3 \\
    \citet{Schnmann_2026} & GPT-2 & MEG, naturalistic listening & $\neg$L3 \\
    \citet{Vankov_2026} & gpt-oss-120b (reasoning model) & Reasoning-trace length manipulation, 6 tasks from \citet{de_Varda_2025} & $\neg$L3 \\
    \citet{Bowers_2025} & Centaur (Llama 3.1 70B) & STM list-length and serial RT probes, prompt manipulations & $\neg$L4 \\
    \bottomrule
  \end{tabularx}
\end{table}

% \begin{table}[h]
%   \ifrevmarks\color{blue}\fi
%   \caption{The four levels of claim located in Marr's levels of analysis, with the evidence typically offered for each and the kind of test that bears on it (examples from Table~\ref{tab:alignment-studies}).}
%   \label{tab:marr}
%   \centering
%   \footnotesize
%   \setlength{\tabcolsep}{4pt}
%   \begin{tabularx}{\textwidth}{@{}l>{\raggedright\arraybackslash}p{2.6cm}>{\raggedright\arraybackslash}X>{\raggedright\arraybackslash}X@{}}
%     \toprule
%     Claim & Marr level targeted & Evidence typically offered & Test that bears on the claim \\
%     \midrule
%     L1 & None; property of the fitted mapping & Encoding/decoding between neural signals and unit activations & Contiguous splits, matched dimensionality, nuisance controls \citep{Hadidi_2026} \\
%     \addlinespace[2pt]
%     L2 & Algorithmic (representation) & As L1, plus RSA and other geometry measures & Agreement across similarity measures \citep{Soni_2026} \\
%     \addlinespace[2pt]
%     L3 & Computational; algorithmic in stronger variants & As L1, plus correlation of brain scores with language-modeling performance & Alternative explanations without the shared objective \citep{Antonello_2023, Schnmann_2026}; manipulating the proposed process \citep{Vankov_2026} \\
%     \addlinespace[2pt]
%     L4 & Computational and algorithmic jointly & Behavioral fit; neural encoding & Algorithmic signatures under manipulation: capacity limits, response times \citep{Bowers_2025} \\
%     \bottomrule
%   \end{tabularx}
% \end{table}

\section{Confounds, limitations, and over-interpretations in alignment studies}
\label{metrics}

\paragraph{Methodological and uncontrolled confounds. } In published studies, alignment can alternatively be attributed to methodological and uncontrolled experimental confounds. For example, \cite{schrimpf2021} reported that language model representations predict human neural responses to identical text input, with some models reaching close to 100\% of the explainable variance. However, as discussed in \citep{Hadidi_2026}, shuffled train-test splits can lead to spurious brain--LLM alignment. As neural signals are highly temporally autocorrelated, high neural predictivity observed under this splitting strategy can be a result of temporal adjacency, not genuine brain--LLM alignment. Under contiguous splits, the reported correlations do not replicate. Additionally, model representations were not projected to a common dimensionality, which favors higher-dimensional models such as GPT-2 XL with 1,600 dimensions. Furthermore, low-level and nuisance features, such as word rate and visual statistics, can inflate the observed alignment if not properly controlled.

\paragraph{Lack of sufficiently robust evaluation methods. } 
\cite{Soni_2026} evaluated the brain alignment of a range of model architectures across multiple datasets using nine similarity measures (e.g., centered kernel alignment [CKA], RSA, and linear predictivity). They found that the choice of measure can alter or even reverse the observed alignment, rendering claims of brain-like networks far from robust. \cite{Margalit_2024} reported that a self-supervised objective combined with cortex-like spatial constraints yields models that best match the ventral temporal cortex, which only held under one of the nine similarity measures. \cite{Soni_2026}. The studies target L1 itself: if the mapping between the two systems' states is unstable, then no inference can be made about any of Marr's levels.
% Similarly, for models of self-supervision and language alignment combination (SLIP) evaluated on the Natural Scenes Dataset, whether language supervision improves brain alignment depended on the measure, with most measures showing little or no difference. These results indicate that conclusions based on a single similarity measure may not be generalizable.

\paragraph{Conflating representation- and behavior-level evidence at the mechanism level.} Even if LLMs mimic human linguistic or/and behavior output, or demonstrate representational similarities, such evidence does not guarantee the same internal mechanism. Stronger mechanistic claims would require outlining the biological underpinnings responsible for representation- and behavior-level observations, in addition to more rigorous perturbation testing \citep{murphy2026no}. 

At the \textbf{representation level}, \cite{goldstein2022} took the encoding of upcoming words before their onset as evidence that the brain and GPT-2 engage in similar next-word prediction. \cite{Schnmann_2026}, however, showed that such pre-onset encoding can be explained by statistical dependencies between neighboring words in naturalistic stimuli, without invoking prediction. Similarly, \cite{schrimpf2021} interpreted the correlation between models' next-word prediction performance and their brain scores as convergence on predictive processing, whereas \cite{Antonello_2023} showed that brain predictivity can be accounted for by how generally useful a model's representations are, requiring no shared predictive computation. Attribution analyses concur: the words that drive brain alignment are largely disjoint from those driving next-word prediction \citep{Proietti_2025}, and untrained models already reach substantial alignment from architectural priors alone \citep{alkhamissi2024}. In Marr's terms, these studies grant the L1 mapping but block the ascent to the computational level: each shows that the data can be explained without the shared objective that L3 attributes to both systems.

% Examples of such violations include \cite{schrimpf2021} and \cite{Binz_2025}. \cite{schrimpf2021} reported that language model representations predict human neural responses to identical text input, with some models reaching close to 100\% of the explainable variance. However, \cite{Hadidi_2026} showed that this result stems from methodological flaws of shuffled train-test. Under contiguous splits, the reported correlations do not replicate. Additionally, model representations were not projected to a common dimensionality, which favours higher-dimensional models such as GPT-2 XL with 1600 dimension.

At the \textbf{behavior level}, \cite{Binz_2025} introduced Centaur, a LLaMA~3.1~70B model fine-tuned on large-scale human experimental data (Psych-101: trial-by-trial choices from 160 experiments and more than 60,000 participants). Throughout various experiments, Centaur demonstrated the ability to predict and simulate human behavior across a wide range of psychological tasks, which the authors proposed as a step toward a unified theory of cognition in the sense of \citet{newell1990}, serving both the computational and algorithmic levels. \cite{Bowers_2025}, however, argued that Centaur was evaluated on overall predictive performance rather than subjected to experimental manipulations. Although Centaur emulates human behavioral outputs, it fails to capture the mechanistic boundaries of human cognitive processes, eliciting un-humanlike performance. For example, it recalled lists of 32 digits perfectly, and when instructed, produced reaction times of 1 ms. This suggests that Centaur functions more as a behavioral role-player that excels at mimicking human input-output patterns than an explanatory model of cognition. Consequently, behavior-level prediction alone cannot substitute for mechanistic explanations. 

Moreover, \cite{Binz_2025} reports that fine-tuning increases the alignment of Centaur's internal representations with human fMRI responses. However, the improvement over the base model is marginal, achieving statistical significance only when pooled across layers ($p = 0.045$ in the sentence reading task). Furthermore, such pooled gains can be confounded by representational dimensionality as well as methodological artifacts \citep{Hadidi_2026}. Taken together, neither the behavioral nor the neural evidence supports the L4 interpretation.

% \rev{Centaur is, moreover, not only a behavioral model. \citet{Binz_2025} also report that fine-tuning increases the alignment of its internal representations with human fMRI responses, using the encoding-model methodology of L1--L3 studies. This evidence, however, is of L1 strength and inherits the limitations discussed above. In a two-step decision task (94 participants), Centaur's representations predicted region-level activity better than those of its base model, and far better than those of a conventional cognitive model; the authors attribute the latter gap to the expressivity of Centaur's representations, which confounds alignment with representational dimensionality \citep{Hadidi_2026}. In a sentence-reading dataset (5 participants), the benefit of fine-tuning was small and significant only when pooled across layers ($\beta = 0.007$, $p = 0.045$), not for any individual layer, and the authors present it as showing that alignment ``remains intact'' after fine-tuning. Since fine-tuning adjusted only low-rank adapters on a frozen base model, both results are relative improvements over alignment the base model already had. To be fair, the two-step analysis held out an entire scanning block for testing and is not subject to the shuffled-split critique. Taken together, Centaur's behavioral evidence fails algorithmic probes and its neural evidence remains at L1, so neither supports the L4 interpretation.}

A similar pattern holds for reasoning models: \cite{de_Varda_2025} took the correlation between reasoning-token counts and human reaction times as alignment in processing cost, but manipulating trace length barely affected accuracy, and token counts did not track the difficulty that slows humans down \citep{Vankov_2026}.

\section{Concluding remarks and design principles}

Prior studies listed in Section~\ref{study_list} reported different degrees of alignment between LLMs and the human brain. As discussed in Section~\ref{metrics}, however, claims of shared computational principles (L3) or theories of cognition (L4) do not follow from predictive success alone, as the linearly-predictable mapping between the two systems is not a discovery about the target system. We further discuss recurring problems within existing works in Appendix~\ref{problems}. In conclusion, those claims require experiments that rigorously control for confounds and test the proposed mechanism directly. In Marr's terms, the common requirement is that the evidence must match the level of the claim. Following \citet{DBLP:journals/tmlr/SucholutskyMWPBKLCGGATC25}'s proposed unifying alignment framework, we outline several design considerations that are standard in other empirical fields and should be equally applied to alignment studies.

\paragraph{Task equivalence.} LLMs and humans must be evaluated on identical tasks using identical metrics; Centaur, for example, was assessed on accuracy alone in a task where humans were assessed on response time \citep{Bowers_2025}. 
% For instance, \cite{Bowers_2025} noted that in the response-time experiments of \cite{Wu_2023}, human participants were assessed on both accuracy and response time, whereas Centaur~\citep{Binz_2025}, which lacks human cognitive constraints, was assessed on accuracy alone.

\paragraph{Data processing.} Preprocessing directly shape the results and, consequently, the strength of the claims they can support. Each step should therefore be justified and validated, since seemingly minor methodological choices, such as how data are split or whether model representations are projected to a common dimensionality, can introduce artifacts that inflate apparent alignment~\citep{Hadidi_2026}.

\paragraph{Causal validation.} Correlational alignment should be corroborated by experiments that manipulated the proposed mechanism, such as controlled group studies in humans and ablation studies in LLMs \citep{murphy2026no}. \citet{Vankov_2026} illustrates the approach: if reasoning-token counts reflected a processing cost shared with humans, varying trace length should have changed model accuracy. 
% ; yet it barely did.

\paragraph{Reproducibility.} Claims of alignment are credible only if they can be independently replicated, which requires that the data, code, model hyperparameters and artifacts, and analysis pipelines be made fully public. For LLMs, this also includes the exact model version, prompts, and decoding settings, since outputs can shift substantially with prompt wording~\citep{Bowers_2025}.

\paragraph{Scope of claims.} Conclusions should not extend beyond what the experimental evidence supports. Results obtained under specific conditions do not justify claims of general or mechanistic brain--LLM alignment. Each and every claim should state the level it targets and rest on evidence that discriminates at that level: predictive fit between the states of two systems licenses L1, not L3 or L4.

% \begin{table}[htbp]
% \centering
% \small
% \renewcommand{\arraystretch}{1.3}
% \newcolumntype{L}{>{\raggedright\arraybackslash}X}
% \begin{tabularx}{\textwidth}{@{} p{2.4cm} L p{2.8cm} L @{}}
% \toprule
% \textbf{Study} & \textbf{Claim} & \textbf{Method} & \textbf{Limitation} \\
% \midrule
% \cite{schrimpf2021}
% & Certain LLMs predict neural responses to language near the noise ceiling.
% & Shuffled train--test splits; last-token representations
% & Insufficient robustness testing and uncontrolled confounds; alignment shown to be partly spurious (\cite{Hadidi_2026}). High dimensionality (GPT-2 XL's residual dimension space is 1600) is another confounding factor as high dimensionality leads to better prediction. \\
% \addlinespace
% \cite{Binz_2025}
% & A fine-tuned Llama~3.1~70B (Centaur) predicts and simulates human behaviour across diverse psychological experiments.
% & Negative log-likelihood of probablities between model and human choices.
% & Population's responses distribution not reported; performance may reflect matching of population-level response distributions (\cite{Suh_2025}) rather than individual behaviour, which was not tested. Results contested by \cite{Bowers_2025}. \\
% \bottomrule
% \end{tabularx}
% \caption{Claims of LLM--human alignment and associated methodological limitations.}
% \label{tab:llm-alignment-critiques}
% \end{table}

\newpage

\section*{Acknowledgments}
We would like to thank Jonathan Ginzburg and Salvador Mascarenhas for helpful discussions and feedback.

\bibliographystyle{plainnat}
\bibliography{references,new_ref}

\appendix
\section{Identifying issues in brain-LLM alignment studies through the framework in \citet{DBLP:journals/tmlr/SucholutskyMWPBKLCGGATC25} }
\label{problems}

\citet{DBLP:journals/tmlr/SucholutskyMWPBKLCGGATC25} proposes a unifying framework for representational alignment that brings together methods from cognitive science, neuroscience, and machine learning. This framework is formulated independently of the type of systems being evaluated and compared and can be directly applied to the comparisons between LLMs and the human brain. It describes five components in alignment studies. The \emph{data} are the stimuli presented to the systems being compared. The \emph{systems} are the entities being compared, such as human participants or neural networks. The \emph{measurements} are what is recorded from each system, such as fMRI responses, behavioral judgments, or hidden-layer activations. This step also includes how the stimuli are presented. Optional \emph{embeddings} transform the raw measurements into representations, e.g., through dimensionality reduction. Finally, an \emph{alignment function} quantifies the agreement between the two resulting representations. The authors further characterize alignment functions along three axes: similarity versus dissimilarity, descriptive versus differentiable, and symmetric versus directional. They also emphasize that different measures afford different inferences and that even a named measure remains underspecified until its exact estimator is determined. In this section, we examine prior works on brain-LLM alignment through this framework and identify four recurring shortcomings.

\paragraph{Limited human data and stimuli.} The first shortcoming concerns the data and the systems. Many studies rely on a small number of participants (e.g., three in \citet{Tang_2023} and \citet{Raugel_2025}, and nine in \citet{goldstein2022}). Results from these datasets may partly reflect the properties of the stimuli rather than language processing in general \cite{Hadidi_2026}. We acknowledge that collecting human data is inherently challenging and expensive. Neuroimaging requires costly scanner time and long recording sessions. Invasive recordings, such as ECoG, are only possible with patients (e.g., patients undergoing epilepsy monitoring \citep{goldstein2022}). These constraints, however, do not justify overinterpreting the data or overgeneralizating beyond what the data can support. Results obtained from a small number of participants or a limited set of stimuli remain study-specific and cannot be seen as unifying claims about how the human brain processes language. \citet{DBLP:journals/tmlr/SucholutskyMWPBKLCGGATC25} notes that the degree of alignment measured can depend dramatically on the dataset used, and that results computed on a dataset that is too restricted may not generalize. They recommend assessing alignment on a dataset as diverse as possible and testing on held-out categories of stimuli (§5.1).

\paragraph{Mismatched presentation of stimuli.} The second shortcoming concerns how stimuli are presented to human participants and LLMs. \citet{DBLP:journals/tmlr/SucholutskyMWPBKLCGGATC25}'s framework assumes a shared set of stimuli, but it explicitly recognizes that the processes for presenting them may differ between systems and treats these processes as part of the measurement step (§3.1, §3.2). If these processes are not properly controlled, additional confounds may be introduced. A considerable number of brain-LLM alignment studies, however, do not account for such differences. For example, participants listened to speech \citep{goldstein2022, Tang_2023, Raugel_2025} or read sentences slowly and sometimes repeatedly \citep{pereira2018}, whereas LLMs were given a written transcript in one pass. In \citet{Binz_2025}, participants performed visual and interactive experiments, while the model received natural-language transcriptions of these experiments.

\paragraph{Lack of a common analysis pipeline.} The third shortcoming concerns the specification of the measurements, embeddings, and alignment function. While most studies report a similar "brain score", they differ in terms of regression type, layer selection, token summarization, noise-ceiling estimation, and cross-validation splits. As a result, scores reported by different studies cannot be compared directly. For instance, \citet{Cloos_2024} reports at least 12 different variations of CKA and proposes a naming convention that uniquely specifies similarity measures, making results easier to compare across studies. Citing \citet{Cloos_2024}, \citet{DBLP:journals/tmlr/SucholutskyMWPBKLCGGATC25} continue to highlight this problem, adding that the choice of the HSIC estimator in CKA alone can have a large impact on the final similarity score (§3.3.5). 

\paragraph{A single metric as evidence of a shared mechanism.} The fourth shortcoming concerns the alignment function itself. Beyond differences in implementation, most studies draw broad conclusions from a single family of measures, e.g., linear predictivity scored by Pearson's $r$ \citep{Kumar_2024, Hosseini_2024, Kauf_2024, Caucheteux_2023, Raugel_2025}. Empirically, \citet{Soni_2026} shows in the visual domain that model rankings and even the direction of significant effects can reverse depending on the chosen measure. \citet{DBLP:journals/tmlr/SucholutskyMWPBKLCGGATC25} recommends that the same conclusions should hold across several measures since each measure is sensitive to different properties of the representations (§3.3.4). The authors also caution that methods that fit parameters, even linear regression, can be too flexible (§3.3.4), and that a non-linear mapping between two high-dimensional spaces is likely to exist (§3.3.2). Nevertheless, high predictive accuracy is often interpreted as evidence that brains and LLMs share computational mechanisms \citep[among others]{schrimpf2021, goldstein2022, Caucheteux_2023}. Such a conclusion is not warranted by predictive accuracy alone, since two systems can produce identical outputs from different representations (§2.3.4).

Taken together, claims of brain-LLM alignment remain difficult to interpret unless every component of the pipeline is properly controlled and reported.

\end{document}